\documentclass[letterpaper]{article}
\usepackage[preprint]{aaai2027}
\usepackage[hyphens]{url}
\usepackage{graphicx}
\usepackage{natbib}
\usepackage{caption}
\usepackage{amsmath}
\usepackage{booktabs}
\usepackage{multirow}

\title{VoxLQ: Longitudinal Brain MRI Interpolation with Actual Follow-Up Intervals and Native 3D Quadratic Deformation}
\author{Xuyang Zheng, Yuchao Xia, Xiaoyong Zhang, Guosong Zhu, Yi Ding}
\affiliations{}

\begin{document}
\maketitle

\begin{abstract}
Missing scans in longitudinal MRI follow-up studies of Alzheimer’s disease disrupt the continuous observation of subject-specific brain structural evolution. Accurately reconstructing these scans poses two key mismatches. At the temporal level, conventional frame interpolation assumes uniformly spaced observations, whereas longitudinal MRI is acquired at irregular follow-up intervals, creating a mismatch between the assumed and actual temporal coordinates. At the spatial level, slice-wise motion modeling introduces a mismatch between two-dimensional motion representations and three-dimensional anatomical evolution. To address these challenges, VoxLQ is introduced as a native 3D quadratic deformation interpolation framework driven by actual follow-up intervals. It formulates motion estimation from four observed scans as 3D anatomical trajectory estimation on a continuous time axis. The two scans outside the target interval provide evidence of local second-order changes. Using the actual follow-up intervals, Lagrange interpolation constructs bidirectional deformation priors for the target time. A temporally conditioned native 3D refinement network then adaptively corrects these priors, followed by voxel-wise fusion to synthesize the target image. Under a unified evaluation protocol on a subject-disjoint ADNI test set, VoxLQ achieves the best reconstruction performance among the evaluated methods, reducing MSE by 10.69\% and improving PSNR by 0.46 dB compared with other methods. Ablation studies further demonstrate the effectiveness of quadratic deformation modeling driven by actual follow-up intervals and the native 3D geometric design.
\end{abstract}

\section{Introduction}

Longitudinal structural MRI captures progressive ventricular enlargement and regionally heterogeneous brain atrophy associated with Alzheimer's disease (AD) \cite{planche2022mristaging, nestor2008ventricular}. In practice, an individual visit may be missed or its scan may be unusable due to acquisition failures or motion artifacts, even when scans from both earlier and later visits remain available. Such interior gaps interrupt otherwise informative longitudinal trajectories, while restricting analysis to fully observed sequences discards usable scans and reduces the effective sample size \cite{yuan2024remind}. Therefore, recovering a plausible scan at an unobserved visit is meaningful not merely as image completion, but as a restoration of a temporally indexed anatomical trajectory.

The problem is deceptively similar to video frame interpolation (VFI): two observations bracket an unknown target time. Representative flow-based VFI methods estimate intermediate motion, then warp the endpoint frames and fuse them \cite{jiang2018superslomo,xu2019qvi,kong2022ifrnet}. In particular, QVI uses four uniformly sampled frames to infer an acceleration-aware quadratic motion trajectory \cite{xu2019qvi}. This unit-interval temporal indexing does not hold for longitudinal MRI, where follow-up intervals vary across visits and subjects. Ignoring the elapsed times treats displacements accumulated over unequal durations as temporally comparable, thereby biasing the inferred velocity and acceleration, and misplacing the target along the inferred trajectory.

Temporal calibration alone does not address the spatial dimensionality of the problem. A brain MRI is a volume rather than a collection of independent video frames. Slice-wise interpolation discards through-plane correspondences. A standard pseudo-3D alternative stacks neighboring slices as input channels, thereby exposing a 2D network to inter-slice context \cite{vu2020multislice}. However, if the estimated displacement fields and warping operations remain two-dimensional, through-plane motion is not explicitly modeled and volumetric deformation coherence is not enforced. This creates a \emph{geometric mismatch between two-dimensional motion representation and three-dimensional anatomical evolution}: predictions may be plausible in each plane without forming a coherent volumetric deformation.

Existing longitudinal MRI models do not yet jointly satisfy these spatial and temporal requirements. ReMiND reconstructs a missing MRI volume by applying 2D convolutions to groups of neighboring slices\cite{yuan2024remind}. Although its output is volumetric, it does not represent deformation as a unified 3D field and thus does not explicitly enforce through-plane coherence. TimeFlow instead predicts a time-conditioned 3D deformation field from two endpoint scans, enabling continuous interpolation and extrapolation \cite{jian2026timeflow}. However, endpoint observations alone provide limited subject-specific evidence for resolving complex and spatial heterogeneous deformation trajectories, as multiple temporal evolutions may produce the same endpoint observations. Additional surrounding scans provide constraints on local changes in deformation velocity, thereby supporting observation-driven estimation of a subject-specific quadratic deformation trajectory. Consequently, neither approach combines four nonuniformly spaced MRI observations with a time-calibrated quadratic motion prior within a native 3D deformation framework. We therefore seek to reformulate the QVI-style prior using actual follow-up intervals while modeling anatomical motion coherently along the through-plane direction.

To this end, we propose VoxLQ, a native 3D framework for quadratic deformation interpolation. Given four observed scans surrounding a missing visit, we use a frozen TransMorph estimator \cite{chen2022transmorph} to obtain four dense 3D displacement fields. Rather than assigning unit spacing to consecutive visits, we normalize the inner interval to $0,1$ and locate the target and outer scans by ratios of their actual follow-up intervals. Lagrange interpolation over these nonuniform coordinates yields two quadratic endpoint-to-target displacement fields,
capturing second-order motion on the actual acquisition schedule. A 3D Gaussian forward-splatting operator converts these fields into target-to-endpoint fields for backward sampling. Finally, a time-conditioned 3D U-Net \cite{ronneberger2015unet,perez2018film} learns bounded coordinate offsets and residual displacements, while a learned voxelwise mask adaptively balances the spatially varying reliability of the two endpoints.

Our contributions are threefold:
\begin{itemize}
    \item We construct a four-observation quadratic deformation prior for irregularly sampled longitudinal MRI by deriving nonuniform-time interpolation coefficients from actual follow-up intervals, thereby avoiding the unit-spacing assumption for observations separated by unequal durations.
    \item We formulate the entire interpolation pipeline natively in 3D, including volumetric flow reversal, time-conditioned coordinate-offset and displacement refinement, trilinear resampling, and voxelwise endpoint fusion. This keeps all three spatial dimensions coupled throughout the pipeline without independent slice processing.
    \item Under a unified subject-disjoint evaluation protocol on ADNI, VoxLQ reduces masked MSE by 10.69\%, respectively, while improving PSNR by 0.46 dB relative to the strongest pairwise baseline re-evaluated under the same protocol.
\end{itemize}

\begin{figure*}[!t]
\centering
\includegraphics[width=\textwidth]{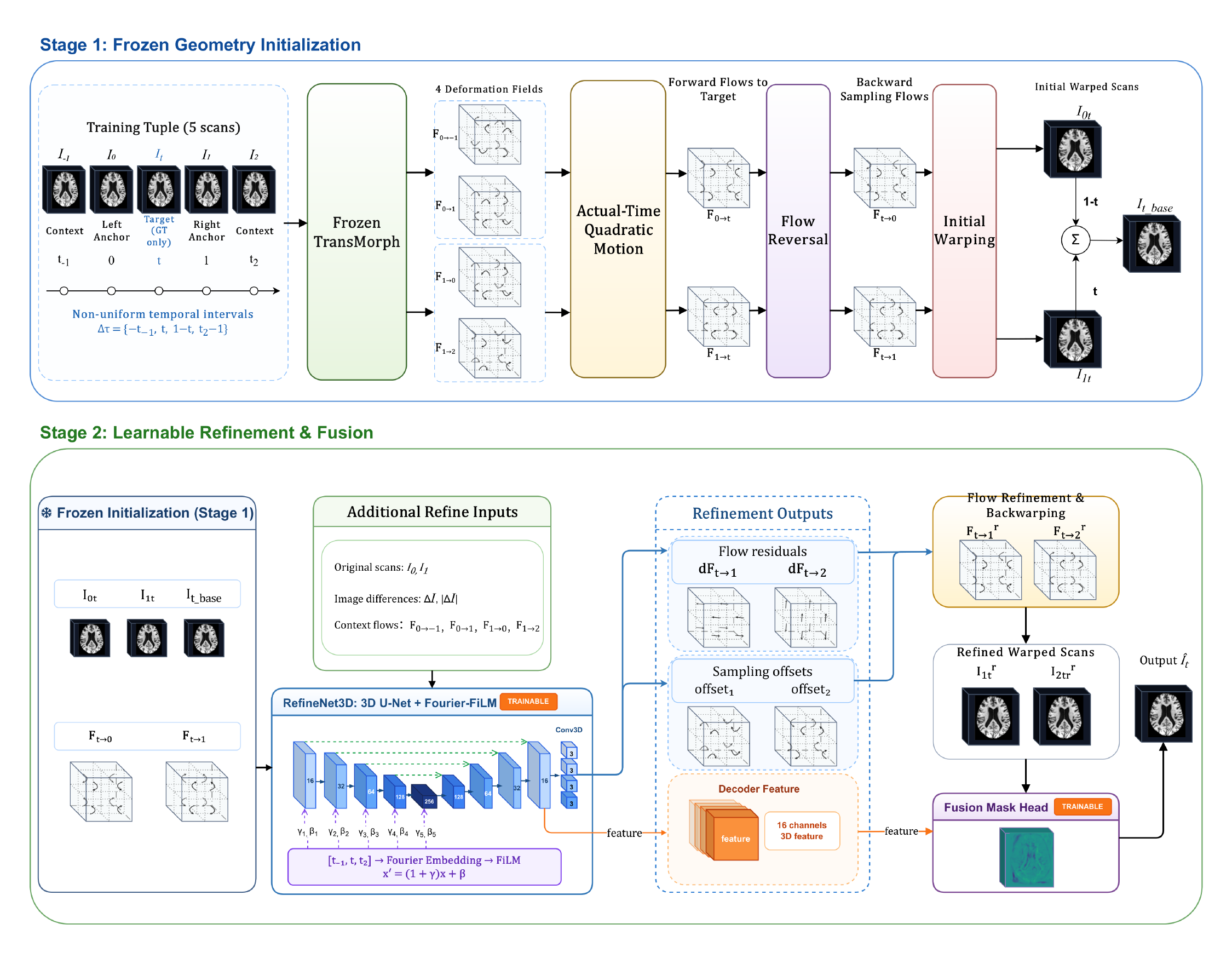}
\caption{Overview of VoxLQ. Stage 1 constructs an actual-time quadratic
deformation prior from four observed 3D scans; the target is used only
for supervision. Stage 2 predicts time-conditioned coordinate offsets
and residual displacements and synthesizes the target through voxelwise
fusion. All operations are volumetric.}
\label{fig:overview}
\end{figure*}

\section{Related Work}

\paragraph{Longitudinal MRI completion and generation.} Classical analyses of incomplete longitudinal cohorts have often modeled missingness at the level of biomarkers or image-derived measures rather than reconstructing the absent scan itself \cite{lo2012missing}. Recent generative models instead synthesize medical images directly. SADM uses a sequence-aware transformer to condition a 3D diffusion model and supports missing-frame and autoregressive longitudinal generation \cite{yoon2023sadm}. TADM predicts future 2D brain MR images from a baseline scan by conditioning diffusion on the elapsed age gap and learning residual intensity changes \cite{litrico2024tadm}. ReMiND directly imputes a missing 3D MRI using conditional diffusion. It applies 2D convolutions to local-continuous multi-slice clips and reassembles their outputs into a whole volume \cite{yuan2024remind}. Although the resulting output is volumetric, this formulation is not based on a dense 3D deformation field. Han and Li explicitly cast longitudinal MRI interpolation as VFI and operate on matched 2D slices across visits. Because the method operates on matched 2D slices, through-plane deformation is not explicitly modeled. \cite{han2026bidirectional}. 

\paragraph{Deformable and longitudinal registration.} Deformable registration establishes dense anatomical correspondences between scans, making displacement fields a natural representation of longitudinal anatomical motion. Learning-based methods directly predict these fields from the input images. VoxelMorph employs a convolutional network \cite{balakrishnan2019voxelmorph}, while TransMorph combines Transformer and convolutional components for unsupervised volumetric registration \cite{chen2022transmorph}. Longitudinal registration methods further incorporate temporal information through implicit-template groupwise alignment, temporally dependent similarity measures, and serial nonlinear registration \cite{wu2012longitudinal,csapo2013temporal, holland2011longitudinal}. More recently, NODER combines latent neural-ODE dynamics with diffeomorphic registration to model 3D image sequences \cite{bai2024noder,chen2018neuralode}.However, as an optimization-based method, it requires
subject-specific fitting, which limits its computational efficiencyand practical scalability. TimeFlow conditions a 3D U-Net on continuous time and introduces interpolation--extrapolation consistency to estimate temporally coherent deformation fields from two scans \cite{jian2026timeflow}. Although TimeFlow supports continuous-time prediction, its two endpoint scans provide limited subject-specific temporal information. Additional surrounding scans can better constrain complex and regionally varying brain deformation trajectories.

\paragraph{Motion-based frame interpolation.}
Representative VFI methods estimate optical flow, warp the input frames
to the target time, and fuse the aligned evidence
\cite{sun2018pwcnet,jiang2018superslomo,kong2022ifrnet}. QVI further uses four equally spaced neighboring frames to construct an acceleration-aware quadratic motion model and introduces flow reversal for frame synthesis \cite{xu2019qvi}. IFRNet efficiently refines bilateral intermediate flows together with intermediate features \cite{kong2022ifrnet}. These methods operate on 2D video frames. In particular, QVI formulates its quadratic model on fixed temporal coordinates, which do not directly account for unequal intervals between clinical visits. Moreover, 2D optical flow does not represent through-plane anatomical deformation in volumetric MRI.

\section{Method}

\subsection{Problem Formulation}

Let $I_k:\Omega\rightarrow\mathbf{R}$ be T1-weighted brain MR volumes on a common voxel domain $\Omega\subset\mathbf{R}^3$. Five chronologically ordered visits are denoted by $(I_{-1},I_0,I_t,I_1,I_2)$, where $I_t$ is hidden from the model and provides supervision. We normalize the inner interval so that $I_0$ is observed at time $0$ and $I_1$ at time $1$. Let $\Delta_{ab}>0$ denote the actual elapsed time from visit $a$ to visit $b$, with $\Delta_{01}=\Delta_{0t}+\Delta_{t1}$. The normalized times are
\begin{equation}
t_{-1}= -\frac{\Delta_{-1,0}}{\Delta_{01}},\quad
t=\frac{\Delta_{0t}}{\Delta_{01}},\quad
t_{2}=1+\frac{\Delta_{1,2}}{\Delta_{01}}.
\label{eq:times}
\end{equation}
The task is to estimate $\hat I(t)$ from $(I_{-1},I_0,I_1,I_2,t_{-1},t,t_{2})$. Unlike unit-spaced video indices, these coordinates preserve the ratios among the actual follow-up intervals: $t$ locates the missing visit inside the observed inner interval, while $t_{-1}$ and $t_{2}$ encode the temporal distance of the outer context. We call an interpolation pipeline \emph{native 3D} when feature extraction, deformation estimation, field reversal, resampling, refinement, and fusion are all defined on $\Omega$, with no independent slice processing or slice-as-channel reorganization.

\subsection{Four-Flow Nonuniform Quadratic Prior}

A frozen 3D registration network estimates four dense displacement fields
\begin{equation}
\begin{aligned}
F_{0,-1}&:I_0\rightarrow I_{-1},&
F_{0,1}&:I_0\rightarrow I_1,\\
F_{1,0}&:I_1\rightarrow I_0,&
F_{1,2}&:I_1\rightarrow I_2.
\end{aligned}
\label{eq:contextflows}
\end{equation}
All temporal operations below are applied pointwise to these 3D vector
fields. We derive the motion from the left endpoint $I_0$; the right
endpoint follows symmetrically. For a voxel $x\in\Omega$, let $v_0(x)$
denote its velocity at normalized time $0$, and assume a temporally
constant acceleration $a_0(x)$ over $[t_{-1},1]$. Omitting $x$ for
clarity, its displacement from time $0$ to an arbitrary time $s$ is
\begin{equation}
\begin{aligned}
F_{0,s}
&=\int_0^s\left(v_0+a_0\xi\right)d\xi\\
&=v_0s+\frac{1}{2}a_0s^2.
\end{aligned}
\label{eq:leftmotion}
\end{equation}
The two registered fields anchored at $I_0$ therefore satisfy
\begin{equation}
\begin{aligned}
F_{0,-1}&=v_0t_{-1}+\frac{1}{2}a_0t_{-1}^2,\\
F_{0,1}&=v_0+\frac{1}{2}a_0.
\end{aligned}
\label{eq:leftconstraints}
\end{equation}
Solving this two-equation system gives
\begin{equation}
\begin{aligned}
a_0&=
\frac{2(F_{0,-1}-t_{-1}F_{0,1})}
{t_{-1}(t_{-1}-1)},\\
v_0&=
\frac{t_{-1}^2F_{0,1}-F_{0,-1}}
{t_{-1}(t_{-1}-1)}.
\end{aligned}
\label{eq:leftparameters}
\end{equation}
Substituting $v_0$ and $a_0$ into Equation~\ref{eq:leftmotion} at
$s=t$ yields the left endpoint-to-target field
\begin{equation}
\begin{aligned}
F_{0,t}
&=v_0t+\frac{1}{2}a_0t^2\\
&=-\frac{t(t-1)}
{t_{-1}(1-t_{-1})}F_{0,-1}
+\frac{t(t-t_{-1})}
{1-t_{-1}}F_{0,1}.
\end{aligned}
\label{eq:leftquad}
\end{equation}
Repeating the same derivation around the right endpoint $I_1$ at time
$1$, using the local coordinate $s-1$ and the fields $F_{1,0}$ and
$F_{1,2}$, gives
\begin{equation}
\begin{aligned}
F_{0,t}&=-w_1F_{0,-1}+w_2F_{0,1},\\
F_{1,t}&=\phantom{-}w_3F_{1,0}-w_4F_{1,2},
\end{aligned}
\label{eq:quadraticflows}
\end{equation}
where
\begin{equation}
\begin{aligned}
w_1&=\frac{t(t-1)}{t_{-1}(1-t_{-1})},&
w_2&=\frac{t(t-t_{-1})}{1-t_{-1}},\\
w_3&=\frac{(1-t)(t_2-t)}{t_2},&
w_4&=\frac{(1-t)t}{(t_2-1)t_2}.
\end{aligned}
\label{eq:quadraticweights}
\end{equation}
Equation~\ref{eq:quadraticweights} is equivalent to Lagrange
interpolation on the nonuniform node sets $(t_{-1},0,1)$ and
$(0,1,t_2)$, with the outer fields providing second-order motion context.
For numerical stability, non-finite weights or weights exceeding $2$
trigger a sample-wise fallback to $t_{-1}=-1$ and $t_2=2$, while
retaining the true target coordinate $t$. This sample-wise fallback avoids mixing
actual-time and clipped coefficients when highly imbalanced follow-up
intervals make the quadratic estimate unreliable. For the linear-prior ablation, we
instead use
\begin{equation}
F_{0,t}^{\mathrm{lin}}=tF_{0,1},\qquad
F_{1,t}^{\mathrm{lin}}=(1-t)F_{1,0},
\label{eq:linearflows}
\end{equation}
which removes both outer fields and their timestamps from the analytic
motion prior rather than merely dropping two terms from the quadratic
equations.
Following QVI \cite{xu2019qvi}, we convert the forward fields
$F_{0,t}$ and $F_{1,t}$ into target-to-endpoint fields $F_{t,0}$ and
$F_{t,1}$ using Gaussian-weighted flow reversal. We implement this
operation on the 3D voxel lattice by splatting each displacement to its
eight neighboring voxels. The reversed fields are then used for
trilinear backward sampling:
$I_{0t}=\mathcal{W}(I_0,F_{t,0})$ and
$I_{1t}=\mathcal{W}(I_1,F_{t,1})$.

\subsection{Time-Conditioned 3D Refinement and Fusion}

Registration errors and local departures from quadratic motion are
corrected by a time-conditioned 3D U-Net without discarding the
analytical prior. Its input combines the endpoint and initially warped
volumes with image-discrepancy cues, contextual deformation fields,
and spatially broadcast maps of the normalized acquisition times.

To condition the refinement on the complete acquisition schedule, we
expand $\mathbf{t}=(t_{-1},t,t_2)$ with four-frequency Fourier features
and map them to a temporal embedding $e_t$ using an MLP. At each of the
five encoder scales, a learned projection produces channel-wise FiLM
parameters and modulates the 3D feature map $H_l$ as
\begin{equation}
\left(\gamma_l,\beta_l\right)=A_l(e_t),\qquad
\widetilde H_l=(1+\gamma_l)\odot H_l+\beta_l,
\label{eq:film}
\end{equation}
where $A_l$ is the scale-specific FiLM projection
\cite{perez2018film}. This modulation allows the same volumetric
features to adapt to different target positions and follow-up
intervals while preserving native 3D processing throughout the U-Net.

Following the offset-based flow refinement introduced in QVI\cite{xu2019qvi}, the modulated 3D U-Net predicts
bounded sampling-coordinate offsets and residual displacements to
correct the two reversed fields. Unlike the original 2D formulation,
these corrections act directly on volumetric displacement fields. The
output heads and FiLM projections are zero-initialized, so refinement
starts from the frozen analytical prior.

The corrected fields produce
$I_{0t}^{f}=\mathcal{W}(I_0,\widetilde F_{t,0})$ and
$I_{1t}^{f}=\mathcal{W}(I_1,\widetilde F_{t,1})$. A shallow 3D head
predicts a voxelwise mask $m(x)\in(0,1)$ from the two warped estimates
and the final refinement features. The target volume is synthesized by
\begin{equation}
\hat I(t)=\frac{(1-t)m I_{0t}^{f}+t(1-m)I_{1t}^{f}}
{(1-t)m+t(1-m)+\epsilon}.
\label{eq:fusion}
\end{equation}
Defining the mask on the 3D voxel lattice allows endpoint reliability
to vary across anatomical regions and tissue boundaries. Its last layer
is zero-initialized, giving $m=0.5$ at initialization and avoiding an
arbitrary endpoint preference.

\subsection{Training Objective}

For volumes $A$ and $B$ with brain mask $Q$, let
$\ell_Q(A,B)=\|Q\odot(A-B)\|_2^2/(\|Q\|_1+\epsilon)$. The primary
reconstruction loss is
\begin{equation}
\mathcal{L}_{\mathrm{rec}}=\ell_M(\hat I(t),I_T),
\end{equation}
where $M$ is the target brain mask. In our ADNI training quintuplets,
the normalized target times are concentrated in the interior of
$[0,1]$, with relatively few samples near either endpoint. Thus,
$\mathcal{L}_{\mathrm{rec}}$ provides limited supervision for boundary
queries. Although the analytical prior is anchored at the endpoints,
the learned refinement and fusion are not guaranteed to preserve these
identities; in preliminary experiments, training with
$\mathcal{L}_{\mathrm{rec}}$ alone produced larger errors at $t=0$ and
$t=1$. We therefore impose the boundary loss
\begin{equation}
\mathcal{L}_{\mathrm{bd}}
=\ell_{M_0}(\hat I(0),I_0)+\ell_{M_1}(\hat I(1),I_1),
\end{equation}
where $M_0$ and $M_1$ are the endpoint brain masks.

To discourage abrupt behavior near the boundaries, we sample four
uniformly spaced predictions in either the left or right endpoint
neighborhood and penalize their third finite difference. For
$J_k=\hat I(t_0+kh)$ and $M_{\mathrm{bd}}=M_0\cap M_1$,
\begin{equation}
\mathcal{L}_{\mathrm{jerk}}
=\frac{1}{|M_{\mathrm{bd}}|}
\sum_{x\in M_{\mathrm{bd}}}
\rho\!\left(J_3(x)-3J_2(x)+3J_1(x)-J_0(x)\right),
\end{equation}
where $\rho(z)=\sqrt{z^2+\epsilon_c^2}-\epsilon_c$ is the Charbonnier
penalty. The default objective is
\begin{equation}
\mathcal{L}=\mathcal{L}_{\mathrm{rec}}+0.05\mathcal{L}_{\mathrm{bd}}+0.01\mathcal{L}_{\mathrm{jerk}},
\end{equation}
with $h=0.1$ and alternating endpoint neighborhoods. Only the 3D refiner and fusion head are optimized with Adam \cite{kingma2015adam}; the registration network and analytical geometry remain frozen.

\section{Experiments}

\subsection{Dataset and Preprocessing}

We construct five-visit sequences from longitudinal ADNI T1-weighted
MRI \cite{toga2015adni}. Subject-level splitting yields 3,073 training quintuplets from
568 subjects, 726 validation quintuplets from 122 subjects, and 636
test quintuplets from 124 subjects. No subject appears in more than one
split.

All scans are processed with a common FreeSurfer-based pipeline
\cite{fischl2012freesurfer}, including motion and bias-field
correction, affine alignment to Talairach space, intensity
normalization, and skull stripping. The resulting brain volumes and
masks are converted to NIfTI format and center-cropped to
$160\times192\times160$. Intensities are clipped at the 1st and 99th
percentiles within the brain mask, linearly scaled to $[0,1]$, and set
to zero outside the mask. Actual month gaps recorded in the split files,
rather than visit indices, define the normalized coordinates in
Equation~\ref{eq:times}.

\subsection{Baselines and Implementation}

The quantitative comparison focuses on native 3D deformation methods. VoxelMorph, TransMorph, and TimeFlow are locally evaluated on the same frozen 636-instance ADNI test CSV as VoxLQ \cite{balakrishnan2019voxelmorph,chen2022transmorph,jian2026timeflow}, then transferred without fine-tuning to 196 OASIS-3 targets \cite{lamontagne2019oasis3}. VoxelMorph and TransMorph estimate the displacement from the two endpoint scans, scale it by the true normalized target time, and warp the starting scan; local TimeFlow instead predicts time-conditioned bidirectional fields and fuses the two endpoint warps. We additionally include the ADNI interpolation result reported for NODER in the TimeFlow paper \cite{bai2024noder,jian2026timeflow}. Because NODER performs subject-specific fitting on the target-domain image sequence, its OASIS result is not treated as a strict zero-shot evaluation.

TransMorph is frozen when estimating the four contextual fields. The time-conditioned 3D refinement U-Net uses base width 16, Group Normalization \cite{wu2018groupnorm}, LeakyReLU activations, average-pooling downsampling, and trilinear upsampling. Training uses batch size 1, learning rate $10^{-5}$, 20 epochs, and seed 42. The training is performed on a single NVIDIA A100 GPU with 80~GB of
memory.

Each locally trained model, including each ablation variant, was trained once with seed 42. The reported means and standard deviations are computed across target instances rather than independent training runs.
\subsection{Evaluation Protocol}

The main reconstruction comparison reports masked MSE, MAE, PSNR,
and 3D SSIM \cite{wang2004ssim}. For locally evaluated methods, every
metric is computed for each target instance inside the same brain mask
and then averaged over 636 ADNI test instances or 196 OASIS zero-shot
instances; PSNR uses a maximum intensity of 1. The OASIS evaluation
applies the ADNI-trained checkpoints without fine-tuning. The reported
ADNI NODER row retains the MAE and PSNR published by TimeFlow
\cite{jian2026timeflow}, with MAE converted from units of $10^{-2}$;
unreported metrics are not inferred. OASIS NODER metrics are omitted
because its subject-specific target-domain fitting is incompatible with
the strict zero-shot protocol used for the local methods.

Deformation plausibility
and smoothness are evaluated using the standard deviation of the
log-Jacobian determinant (SDlogJ) and the non-diffeomorphic voxel (NDV)
ratio. SDlogJ measures irregular local volume changes, whereas the NDV
ratio measures the proportion of foreground brain voxels with
non-positive Jacobian determinants and therefore detects folding or
non-diffeomorphic transformations. Lower values indicate more regular
deformation. Both metrics are computed within the interior target-brain
mask. For bidirectional methods, SDlogJ is averaged over the two
target-time fields, whereas the NDV numerator and denominator are
pooled across both fields.

\begin{table*}[t]
\centering
\small
\setlength{\tabcolsep}{4pt}
\begin{tabular}{llcrrrr}
\toprule
Dataset & Method & Temporal input & MSE $\downarrow$ & MAE $\downarrow$ & PSNR $\uparrow$ & 3D SSIM $\uparrow$ \\
\midrule
\multirow{5}{*}{ADNI} & VoxelMorph & 2 scans & 5.65$\pm$2.91 & 5.18$\pm$1.20 & 22.89$\pm$1.81 & 0.894$\pm$0.039 \\
& TransMorph & 2 scans & 5.60$\pm$2.90 & 5.18$\pm$1.19 & 22.94$\pm$1.81 & 0.895$\pm$0.039 \\
& TimeFlow & 2 scans & 5.23$\pm$2.78 & 5.00$\pm$1.18 & 23.25$\pm$1.85 & 0.903$\pm$0.037 \\
& NODER & Full sequence & -- & 5.50$\pm$0.90 & 23.20$\pm$1.50 & -- \\
& VoxLQ (ours) & 4 scans & \textbf{4.67$\pm$2.41} & \textbf{4.83$\pm$1.08} & \textbf{23.71$\pm$1.77} & \textbf{0.907$\pm$0.034} \\
\midrule
\multirow{5}{*}{\shortstack{OASIS\\zero-shot}} & VoxelMorph & 2 scans & 8.21$\pm$23.36 & 5.82$\pm$3.32 & 22.18$\pm$2.29 & 0.845$\pm$0.072 \\
& TransMorph & 2 scans & 8.53$\pm$23.95 & 5.95$\pm$3.43 & 22.02$\pm$2.34 & 0.840$\pm$0.075 \\
& TimeFlow & 2 scans & 6.73$\pm$4.26 & 5.67$\pm$1.59 & 22.29$\pm$2.17 & \textbf{0.850$\pm$0.051} \\
& NODER & Full sequence & -- & -- & -- & -- \\
& VoxLQ (ours) & 4 scans & \textbf{6.44$\pm$3.19} & \textbf{5.64$\pm$1.30} & \textbf{22.36$\pm$1.96} & 0.849$\pm$0.048 \\
\bottomrule
\end{tabular}
\caption{Reconstruction comparison on the subject-disjoint ADNI test set (636 target instances) and the OASIS zero-shot test set (196 target instances). Available entries are reported as mean$\pm$standard deviation; MSE and MAE are shown in units of $10^{-3}$ and $10^{-2}$, respectively. NODER values follow TimeFlow \cite{jian2026timeflow}. OASIS results use ADNI-trained models without fine-tuning. MSE and MAE are computed within the brain mask, and PSNR assumes an intensity range of $[0,1]$. Bold indicates the best mean in each dataset block.}

\label{tab:main}
\end{table*}

\subsection{Ablation Design}

We evaluate the analytical motion prior of VoxLQ.
Table~\ref{tab:motion-prior} isolates the prior before
learned refinement. Linear motion uses only the two endpoint flows;
uniform-context quadratic motion uses all four contextual flows but
fixes the outer normalized timestamps to $t_{-1}=-1$ and $t_2=2$ while
retaining the true target coordinate $t$; actual-time quadratic motion
uses $(t_{-1},t,t_2)$ derived from the acquisition intervals.
Each prior variant is paired with a separately trained refinement and
fusion module. To quantify how strongly that learned stage modifies
its analytical initialization, let
$\mu(X)=|X|^{-1}\sum_i|X_i|$ denote the mean absolute value over all
spatial locations and vector components. For the residual-flow outputs
$\Delta F_{t1},\Delta F_{t2}$ and sampling-coordinate offsets
$O_1,O_2$, we define
\begin{equation}
\begin{aligned}
B_{\Delta F}
&=\tfrac{1}{2}\left[\mu(\Delta F_{t1})+\mu(\Delta F_{t2})\right],\\
B_{\mathrm{off}}
&=\tfrac{1}{2}\left[\mu(O_1)+\mu(O_2)\right],\\
B_{\mathrm{total}}&=B_{\Delta F}+B_{\mathrm{off}}.
\end{aligned}
\label{eq:correction-burden}
\end{equation}
These quantities are computed per target instance and then averaged
over the ADNI test set. They measure the magnitude of the learned
correction rather than reconstruction accuracy; lower burden indicates
a smaller modification of the prior, but does not by itself imply a
better prior.

\begin{table*}[t]
\centering
\small
\setlength{\tabcolsep}{3.5pt}
\begin{tabular}{lrrrrrrrr}
\toprule
& \multicolumn{4}{c}{Initial reconstruction} & \multicolumn{4}{c}{After learned correction} \\
\cmidrule(lr){2-5}\cmidrule(lr){6-9}
Motion prior & MSE $\downarrow$ & MAE $\downarrow$ & PSNR $\uparrow$ & SSIM $\uparrow$ & MSE $\downarrow$ & MAE $\downarrow$ & PSNR $\uparrow$ & SSIM $\uparrow$ \\
\midrule
Linear & 0.005745 & 0.05280 & 22.82 & 0.8896 & 0.004765 & 0.04884 & 23.61 & 0.9051 \\
Uniform-context quadratic & 0.005307 & 0.05059 & 23.16 & 0.8981 & \textbf{0.004661} & 0.04834 & \textbf{23.72} & \textbf{0.9072} \\
Actual-time quadratic (ours) & \textbf{0.005142} & \textbf{0.04991} & \textbf{23.28} & \textbf{0.9000} & 0.004666 & \textbf{0.04830} & 23.71 & \textbf{0.9072} \\
\bottomrule
\end{tabular}
\vspace{2pt}

\begin{tabular}{lrrr}
\toprule
Motion prior & $\Delta F$ burden $\downarrow$ & Offset burden $\downarrow$ & Total burden $\downarrow$ \\
\midrule
Linear & 0.2979 & 0.4514 & 0.7492 \\
Uniform-context quadratic & \textbf{0.2549} & \textbf{0.2873} & \textbf{0.5423} \\
Actual-time quadratic (ours) & 0.2705 & 0.4190 & 0.6895 \\
\bottomrule
\end{tabular}
\caption{Motion-prior ablation on the subject-disjoint ADNI test set,
evaluated before and after separately trained refinement and fusion.
Bold indicates the best result in each column.}

\label{tab:motion-prior}
\end{table*}

\begin{figure*}[!t]
\centering
{\setlength{\tabcolsep}{1mm}
\renewcommand{\arraystretch}{0.95}
\small
\begin{tabular}[c]{@{}c*{5}{cc}@{}}
\multicolumn{1}{c}{GT}
& \multicolumn{2}{c}{VoxelMorph}
& \multicolumn{2}{c}{TransMorph}
& \multicolumn{2}{c}{NODER}
& \multicolumn{2}{c}{TimeFlow}
& \multicolumn{2}{c}{VoxLQ (ours)} \\
\cmidrule(lr){1-1}\cmidrule(lr){2-3}\cmidrule(lr){4-5}\cmidrule(lr){6-7}\cmidrule(lr){8-9}\cmidrule(lr){10-11}
& Pred. & Diff. & Pred. & Diff. & Pred. & Diff. & Pred. & Diff. & Pred. & Diff. \\
\includegraphics[width=0.070\textwidth]{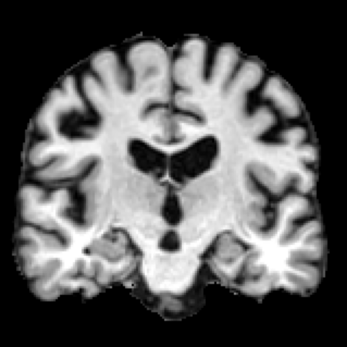}
& \includegraphics[width=0.070\textwidth]{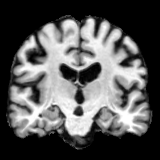}
& \includegraphics[width=0.070\textwidth]{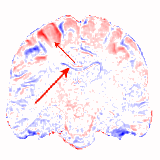}
& \includegraphics[width=0.070\textwidth]{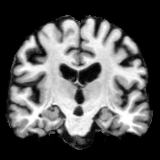}
& \includegraphics[width=0.070\textwidth]{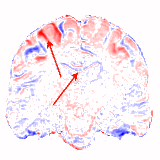}
& \includegraphics[width=0.070\textwidth]{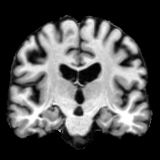}
& \includegraphics[width=0.070\textwidth]{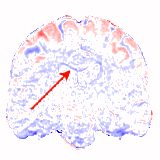}
& \includegraphics[width=0.070\textwidth]{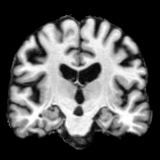}
& \includegraphics[width=0.070\textwidth]{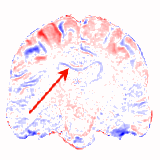}
& \includegraphics[width=0.070\textwidth]{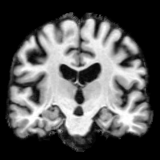}
& \includegraphics[width=0.070\textwidth]{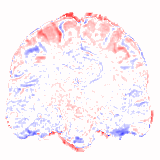} \\
\includegraphics[width=0.070\textwidth]{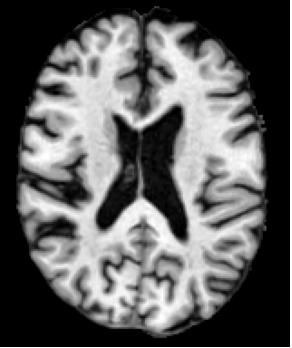}
& \includegraphics[width=0.070\textwidth]{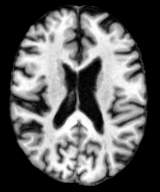}
& \includegraphics[width=0.070\textwidth]{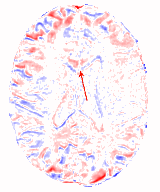}
& \includegraphics[width=0.070\textwidth]{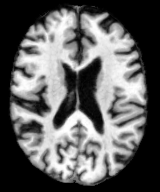}
& \includegraphics[width=0.070\textwidth]{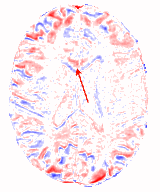}
& \includegraphics[width=0.070\textwidth]{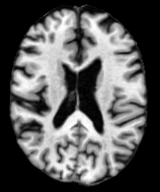}
& \includegraphics[width=0.070\textwidth]{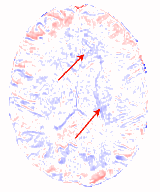}
& \includegraphics[width=0.070\textwidth]{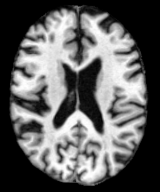}
& \includegraphics[width=0.070\textwidth]{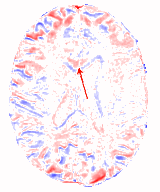}
& \includegraphics[width=0.070\textwidth]{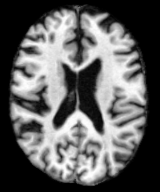}
& \includegraphics[width=0.070\textwidth]{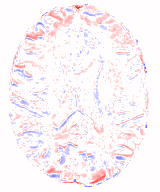} \\
\includegraphics[width=0.070\textwidth]{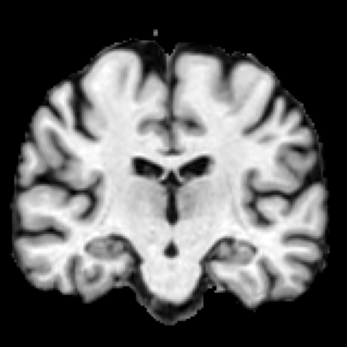}
& \includegraphics[width=0.070\textwidth]{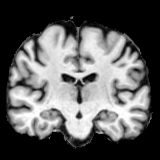}
& \includegraphics[width=0.070\textwidth]{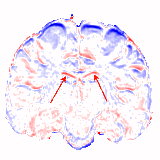}
& \includegraphics[width=0.070\textwidth]{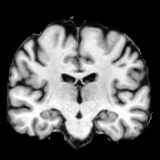}
& \includegraphics[width=0.070\textwidth]{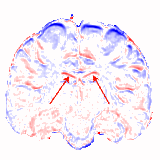}
& \includegraphics[width=0.070\textwidth]{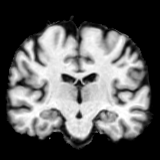}
& \includegraphics[width=0.070\textwidth]{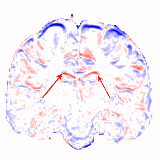}
& \includegraphics[width=0.070\textwidth]{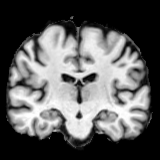}
& \includegraphics[width=0.070\textwidth]{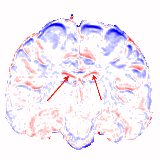}
& \includegraphics[width=0.070\textwidth]{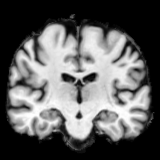}
& \includegraphics[width=0.070\textwidth]{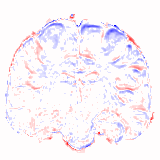} \\
\includegraphics[width=0.070\textwidth]{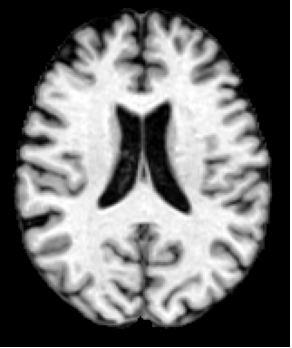}
& \includegraphics[width=0.070\textwidth]{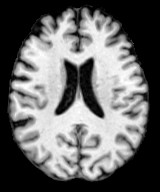}
& \includegraphics[width=0.070\textwidth]{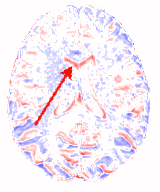}
& \includegraphics[width=0.070\textwidth]{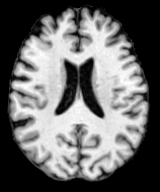}
& \includegraphics[width=0.070\textwidth]{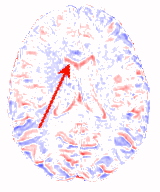}
& \includegraphics[width=0.070\textwidth]{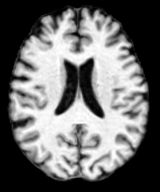}
& \includegraphics[width=0.070\textwidth]{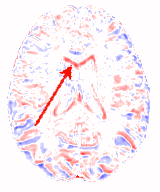}
& \includegraphics[width=0.070\textwidth]{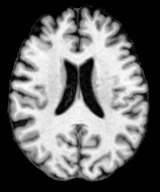}
& \includegraphics[width=0.070\textwidth]{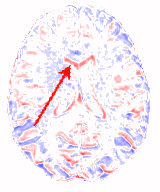}
& \includegraphics[width=0.070\textwidth]{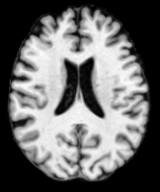}
& \includegraphics[width=0.070\textwidth]{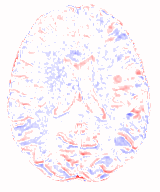}
\end{tabular}
\hfill
\raisebox{-1.3in}{%
  \includegraphics[height=1.35in]{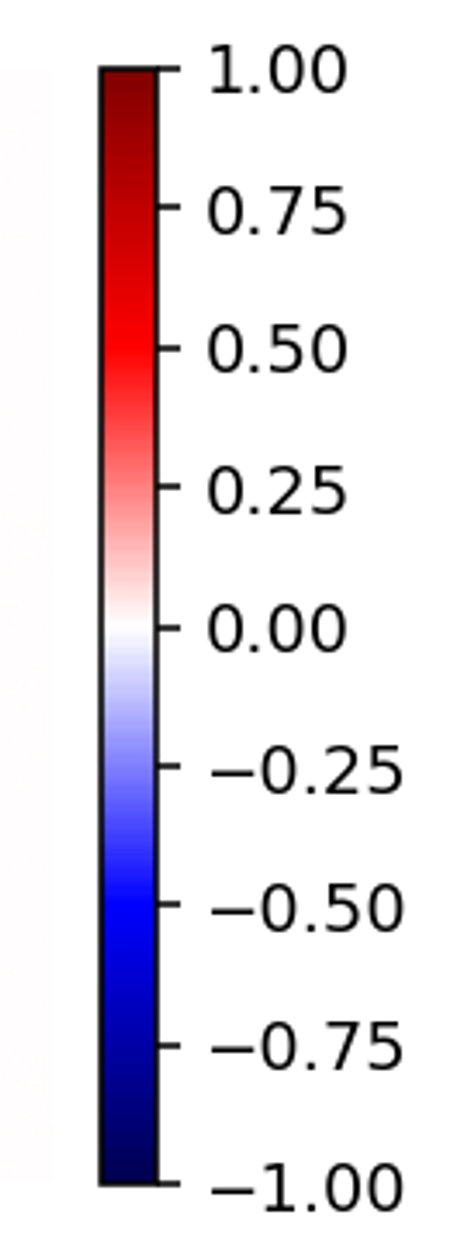}%
}
}
\caption{Qualitative reconstruction comparison using coronal and axial slices from two ADNI test samples. The top two rows show the first sample, and the bottom two rows show the second. The leftmost column shows the ground-truth target $I_T$; for each method, ``Pred.'' shows the reconstructed target $\hat I_T$, and ``Diff.'' shows the signed intensity error $\hat I_T-I_T$. All intensity images share the range $[0,1]$, and all difference maps use the common color bar at right. Absolute errors below $0.05$ are suppressed for visibility.}

\label{fig:qualitative}
\end{figure*}

\subsection{Results and Analysis}

\begin{table}[t]
\centering
\small
\setlength{\tabcolsep}{3pt}
\begin{tabular}{lcc}
\toprule
Method & SDlogJ mean $\downarrow$ & NDV ratio $\downarrow$ \\
\midrule
VoxelMorph & 2.4 & \textbf{0.00} \\
TransMorph & 5.4 & 0.02 \\
TimeFlow & \textbf{1.4} & \textbf{0.00} \\
VoxLQ (ours) & 3.6 & \textbf{0.00} \\
\bottomrule
\end{tabular}
\caption{Deformation-regularity comparison on the subject-disjoint ADNI
test set. Both metrics are reported in units of $10^{-2}$; lower is
better. Bold indicates the best result in each column.}
\label{tab:local-jacobian}
\end{table}

\paragraph{Reconstruction accuracy and zero-shot transfer.}
 On ADNI, relative to the strongest matched baseline TimeFlow, VoxLQ reduces masked MSE from 0.005225 to 0.004666 and MAE from 0.04995 to 0.04830, improves PSNR from 23.25 to 23.71 dB, and increases 3D SSIM from 0.9029 to 0.9072. On OASIS zero-shot evaluation, VoxLQ achieves the
best MSE, MAE, and PSNR, while TimeFlow retains a marginally higher
3D SSIM (0.8498 versus 0.8490). The large OASIS MSE standard deviations
of VoxelMorph and TransMorph are driven by a few cross-domain failure
cases.

\paragraph{Motion prior and correction burden.}
Table~\ref{tab:motion-prior} shows that the actual-time quadratic prior
gives the strongest reconstruction before learned refinement: relative
to uniform-context quadratic motion, it reduces MSE from 0.005307 to
0.005142 and MAE from 0.05059 to 0.04991, while increasing PSNR from
23.16 to 23.28 dB and 3D SSIM from 0.8981 to 0.9000. Both quadratic
variants substantially outperform the two-endpoint linear prior,
supporting the use of outer context and second-order motion. After
separately trained refiners are applied, the two quadratic variants
become nearly indistinguishable: uniform-context quadratic motion has
the best MSE and PSNR, actual-time quadratic motion has the best MAE,
and both reach 0.9072 SSIM. Across all three priors, refinement and
fusion improve every reconstruction metric, confirming their ability
to correct errors remaining in the analytical initialization. However, the raw
correction magnitude does not follow the initial-quality ordering:
uniform-context quadratic motion has the lowest total burden (0.5423),
compared with 0.6895 for actual-time quadratic motion and 0.7492 for
linear motion. This difference is driven mainly by the coordinate-offset branch
(0.2873 versus 0.4190), whereas the residual-flow burdens are closer
(0.2549 versus 0.2705). A plausible explanation is that fixing the outer
timestamps standardizes the quadratic coefficients and narrows the
distribution of prior-field magnitudes seen by the refiner. In contrast,
actual-time coefficients vary with the external follow-up gaps, and the
refiner may use larger coordinate shifts when these sample-specific
coefficients amplify local errors in the frozen contextual
registrations. Because correction magnitude is not directly regularized
and each variant has its own trained refiner and fusion head, lower
burden does not imply a more accurate prior. Thus, actual-time
calibration is supported most directly at the explicit-prior stage,
while correction burden is treated as a diagnostic rather than a
standalone superiority measure.

\paragraph{Anatomical and geometric consistency.}
Figure~\ref{fig:qualitative} presents paired reconstructions and signed difference maps in central coronal and axial views of two representative test cases. These views expose residual intensity errors around the ventricular boundaries, cortical folds, and superior/inferior brain limits under identical display ranges. 

\paragraph{Deformation regularity.}
Table~\ref{tab:local-jacobian} shows that VoxLQ has a higher mean
SDlogJ than the strongest baseline. This is expected because the 3D
refiner applies coordinate-offset and residual-flow corrections to the
analytical prior, allowing more spatially localized variation in the
final deformation fields. Importantly, VoxLQ has nearly the same NDV ratio as the strongest baseline. Together
with the improved reconstruction accuracy, these results suggest that
the refiner uses more detailed local deformations to align the endpoint
images with the target anatomy without a measurable increase in
irreversible folding at the reported precision.

\section{Discussion}

VoxLQ addresses both temporal and geometric representation mismatches. Temporally, actual follow-up intervals determine the normalized coordinates used by the quadratic deformation prior, avoiding the unit-spacing assumption inherited from video interpolation. Spatially, the anatomical trajectory is manipulated as one 3D geometric object through a four-flow prior, 3D field reversal, trilinear volume resampling, a 3D multiscale refiner, and voxelwise fusion. Table~\ref{tab:motion-prior} isolates the contribution of the motion prior.

The method has two main limitations. First, VoxLQ is currently
restricted to interpolation. When the target time lies outside the
observed interval, quadratic extrapolation can assign large
coefficients to the contextual deformation fields, amplifying both the
estimated anatomical displacement and errors inherited from frozen
pairwise registration. The current formulation is therefore not
suitable for future-scan forecasting. Second,
dense $160\times192\times160$ 3D processing requires multiple
volumetric deformation fields and multiscale feature maps to be held in
memory, resulting in substantial memory consumption and limiting the
batch size and applicability to higher-resolution volumes.

\section{Conclusion}

We introduced VoxLQ, a native 3D reformulation of four-frame quadratic interpolation for irregular longitudinal brain MRI. By fitting the quadratic deformation prior on normalized coordinates derived from actual follow-up intervals, VoxLQ retains second-order motion context without treating unequal visit gaps as unit-spaced observations. It then reverses and refines the prior on the voxel lattice and synthesizes the target through voxelwise endpoint fusion. On the unified local subject-disjoint ADNI evaluation, VoxLQ reduces masked MSE by 10.69\% and improves PSNR by 0.46 dB over the strongest locally re-evaluated pairwise baseline. The motion-prior ablation further supports the contribution of quadratic modeling with actual follow-up intervals, while future-scan extrapolation and memory efficiency remain open challenges.

\bibliography{references}

\end{document}